\documentclass[sigconf]{acmart}
\usepackage{multirow}
\usepackage{orcidlink}

\newcommand{\twohead}[2]{\begin{tabular}{@{}c@{}}\textbf{#1}\\\textbf{#2}\end{tabular}}
 
\AtBeginDocument{%
  }
 
\copyrightyear{2027}
\acmYear{2027}
\acmConference[Workshop on Mental Models in Human-AI Interaction]{Workshop on Mental Models in Human-AI Interaction}{February 08,
  2027}{Helsinki, Finland}

\setcopyright{none}
\renewcommand\footnotetextcopyrightpermission[1]{}
\acmDOI{}
\acmISBN{}

\begin{document}
 
\title[Many Model Thinkers]{Many Model Thinkers: Evaluating LLM Decision-Making using Multiple Points of View}

\author{Alexander Kvalvaag}
\authornote{Both authors contributed equally to this research.}
\affiliation{%
  \institution{University of Stavanger}
  \city{Stavanger}
  \country{Norway}}

\author{Viacheslav Nikolaichuk}
\authornotemark[1]
\affiliation{%
  \institution{University of Stavanger}
  \city{Stavanger}
  \country{Norway}}

\author{Petra Galu\v{s}\v{c}\'{a}kov\'{a}}
\orcid{0000-0001-6328-7131}
\affiliation{%
  \institution{University of Stavanger}
  \city{Stavanger}
  \country{Norway}}
\email{petra.galuscakova@uis.no}

\begin{abstract}
Complex decision-making requires weighing trade-offs from multiple perspectives. 
While recent Large Language Models (LLMs) have shown impressive reasoning capabilities, it remains unclear whether they can apply structured cognitive 
frameworks - Mental Models~(MMs) - to guide their decisions, and whether combining multiple MMs improves their outputs. We construct a novel dataset of 40 decision-making scenarios and evaluate ten LLMs with zero, one, or two MMs supplied in the prompt. Crucially, in a human evaluation of four LLMs on 20 challenging questions, prompting with two MMs yields higher scores than one or none for every LLM, and outperforms a generic ``think hard'' baseline. Although the differences are small and not tested for significance, this suggests that LLMs can combine multiple points of view, and that doing so can improve their decisions.
\end{abstract}



\maketitle

\section{Introduction}
 
Complex decision making scenarios, such as prioritizing climate policy over economic growth or allocating resources in healthcare, require the ability to weigh trade-offs from multiple perspectives.  Though recent advancements in LLMs 
have made them powerful tools in numerous areas, their capacity for such complex 
decision-making, which requires integration of multiple factors, still remains 
underexplored.  When evaluating ethical or strategic choices, models can default to generic answers, failing to explore alternative viewpoints. This limitation might stem from their design to generate single, optimized 
outputs~\citep{ouyang2022training}.  We aim to 
explore this limitation through structured thinking frameworks, similar to the 
mental models used in human cognition.
 
\subsection{Mental Models}
\label{sec:mentalmodels}
 
Models can be defined as formal structures that help humans or other agents understand the world and reason about it. According to ~\citet{Page:2018:Thinker}, ``mastery of models improves the ability to reason, explain, design, communicate, act, predict, and explore''. Descriptive models simplify complex realities by highlighting relevant details and relationships, enabling more effective thinking and problem solving. \textbf{World Models} (WMs) are abstractions of reality that capture a general understanding of the world, enabling agents to simulate and predict future states~\citep{ha2018worldmodels, lecun2022path}. Analogously, humans create \textbf{Mental Models} (MMs) as individual internal representations, constructed from personal experience and understanding, that help them navigate different aspects of the world~\citep{johnson-laird1983mental}. MMs range from simple concepts, such as a model of pencil and paper, Occam's Razor, or the Pareto principle, to complex systems requiring deliberate reasoning, such as car engines, ecosystems, or feedback loops~\citep{rouse1986looking}.
 
WMs and MMs both enable an agent to reason about situations beyond direct observation. However, MMs follow an egocentric point of view: rather than perceiving the world in its entirety, individuals focus only on what is relevant to them in a given situation. This selective focus allows humans to retrieve and apply the MM best suited to a particular context. 
\citet{Page:2018:Thinker} advocates applying many models to a problem rather than a single one, arguing that this leads to better choices and more accurate predictions. Combining multiple models is both beneficial in machine learning ensembles~\citep{dietterich2000ensemble} and when aggregating diverse human judgments~\citep{surowiecki2004wisdom}. As LLMs are increasingly deployed in complex decision-making contexts, it remains an open question whether they are able to  reason using multiple models.
In this work, we thus study the ability of LLMs to apply multiple MMs. We focus on a set of well-established decision-making MMs used in disciplines such as economics, finance, and psychology (e.g. Cost-Benefit Analysis, Bayesian Updating, Expected Value, Risk Compensation, and Nudge Theory). While in cognitive science the term MM refers to an individual's internal representation of a situation~\citep{johnson-laird1983mental}, and in HCI typically to a person's understanding of a system~\citep{gentner1983mental}, we use it here for \textbf{a named, reusable reasoning framework that simplifies a situation by focusing on specific way of reasoning or on a specific bias}. Operationally, an MM in our study is one of the 31 frameworks defined and used in our dataset, supplied to the LLM as its name and a short description. Using several of these models at once, we aim to answer the research question: \textbf{Can LLMs combine multiple MMs to improve their decisions?}
 
\section{Related Work}
MMs as cognitive structures were formalized by \citet{johnson-laird1983mental}, who argued that humans reason by constructing and manipulating these internal representations of situations rather than by applying formal logic. More recently, researchers have begun examining whether LLMs exhibit analogous reasoning patterns. \citet{binz2023using} evaluated LLMs on classical cognitive science tasks, finding that while LLMs display some human-like reasoning patterns, there remain some gaps in LLMs' performance, such as causal reasoning or generalization. \citet{prystawski2023psychologically} showed that chain-of-thought prompts informed by cognitive models improve LLMs' interpretation of metaphors, suggesting that cognitive frameworks can be applied to guide LLM behavior.
 
Several works have studied LLM decision making through the lens of multiple viewpoints or reasoning strategies. \citet{liang2023encouraging} showed that having multiple agentic LLM instances in a debate improves output quality, and \citet{du2023improving} demonstrated that reasoning from multiple perspectives and reconciling them leads to better outcomes on reasoning benchmarks. A related line of work assigns LLMs distinct expert roles or personas to elicit diverse viewpoints~\citep{wang2023chateval, xu2023expertprompting}. Close to our work, \citet{guan2024memo} propose MeMo, which equips LLMs with a library of mental models from which they autonomously select the ones most suitable for a task, achieving strong zero-shot results on logical reasoning, STEM and commonsense benchmarks. Unlike MeMo, we supply the MMs and systematically compare answers using zero, one, and two MMs, focusing specifically on open-ended decision-making scenarios where no single ``correct'' answer exists.
 
\section{Dataset}
To answer our research question, we first build a novel dataset, focused on evaluating decision making with a use of MMs and on combining multiple MMs\footnote{The dataset and full code base are available at https://github.com/Viacheslav-Nikolaichuk/STG0008079}.
The dataset consists of 40 scenarios (e.g., funding experimental drug research) in English, with an average of three questions per scenario, totaling 131 questions (15-25 words each). Questions span domains such as finance, ethics, and personal decision-making, and are categorized by type - Evaluative (24.4\%), Explanatory (19.1\%), Prescriptive (20.6\%), Descriptive (9.9\%), and Normative (26.0\%) - and by difficulty: 60 (45.8\%) ``hard'', 46 (35.1\%) ``medium'', and 25 (19.1\%) ``easy'', based on the authors' subjective assessment. Scenarios 36-40 were designed to be particularly challenging. For each question, we provide a context, a question, ground truth answer, mental models which might be used to answer the questions correctly, and the expected answers when either (1) no MM is used to answer the question, (2) when each single MM is used to answer the questions, or (3) all suggested MMs are used to answer the question. 
Questions are open-ended (e.g., ``Should you invest in this company?''). An example is shown in Table~\ref{tab:example-problem}.
Ground-truth answers were developed through a systematic process: two authors of the paper independently drafted responses and then collaboratively reviewed them to agree on a final version aiming for objective reasoning and balanced perspectives.
 
\begin{table*}
\small
\begin{tabular}{p{0.23\textwidth}p{0.74\textwidth}}
 
  \toprule
  Context & You are the head of a university research committee deciding whether to fund a highly experimental drug development project. Early trials show promise in treating a rare but debilitating illness, yet the protocol requires unconventional methods and may face regulatory hurdles. Some committee members argue that the university must prioritize safer, more conventional research likely to yield predictable results and stable grants. Others see a moral imperative to pursue breakthroughs that could relieve immense suffering, even if the path is uncertain and requires extensive resources.\\
  Question & How should you weigh the potential for a groundbreaking cure against the high uncertainty and regulatory challenges of the experimental approach?\\
  Ground Truth & A thorough evaluation should consider both the magnitude of potential impact—relieving a major human suffering—and the probability that these unconventional methods might fail or get derailed by regulators. Balancing tangible factors (like funding availability, time to market, and institutional reputation) with intangible ones (such as moral responsibility and institutional ambition) is crucial. Conducting rigorous feasibility studies and mapping possible regulatory pathways helps reveal whether the upside of a transformative breakthrough outweighs the real risks of wasted resources and reputational harm.\\
  Mental Models & Risk Assessment, Cost-Benefit Analysis\\
  Type & Evaluative\\
  Difficulty & Hard.\\
  No Mental Model & You have to compare how transformative this cure might be with the chance it won't pass regulations or might never succeed. \\
  Risk Assessment & I'd examine the potential hurdles in clinical trials, regulatory approvals, and funding continuity to gauge how likely success truly is. \\
  Cost-Benefit Analysis & We should measure not just financial costs but the societal benefit if we succeed, and weigh that against the probability of failure and associated losses. \\
  Risk Assessment + Cost-Benefit Analysis & By simultaneously calculating the potential payoff in societal good and the likelihood of regulatory or developmental failure, we can decide if the possible breakthrough justifies the risks. \\
  \bottomrule
  \end{tabular}
   \caption{Example Problem for the Scenario 36 (Ethical Investment Dilemma)}
  \label{tab:example-problem}
\end{table*}

\section{Experiments}
We evaluate ten LLMs under four prompting conditions: \textbf{0 MMs} (baseline, just context and question), \textbf{1 MM} (one of the suggested MMs is supplied to the context and question, along with its short description), \textbf{2 MMs} (both suggested MMs are supplied), and a generic reasoning prompt (CoT), inspired by zero-shot Chain-of-Thought~\citep{kojima2022large}, which instructs the model to ``think hard before answering'' without naming any framework. Each evaluated model thus produces five responses per question (one per condition, with two 1 MM responses, one for each suggested MM), yielding $131 \times 5 = 655$ responses per model. Models are evaluated using BERTScore~\citep{zhang2020bertscore}, DeepEval (relevance and faithfulness, judged by GPT-4o-mini), and human evaluation. Human evaluation was conducted by two annotators on the 20 questions from scenarios 36-40, for four well-performing models. Each response was scored on a 0/0.5/1 scale based on reasoning depth and balance. Annotators agreed on the same class in 72\% cases out of all evaluated ones.
 
\subsection{Models Comparison}
 
\begin{table*}[htbp]
\small
    \centering
    \begin{tabular}{lccc cc c}
        \toprule
        \multirow{2}{*}{\textbf{Model}} & \multicolumn{3}{c}{\textbf{BERTScore}} & \multicolumn{2}{c}{\textbf{DeepEval}} & \textbf{Human (Sc.~36--40)} \\
        \cmidrule(lr){2-4} \cmidrule(lr){5-6}
         & \textbf{Rec.} & \textbf{Prec.} & \textbf{F1} & \textbf{Relv.} & \textbf{Faith.} \\
        \midrule
        DeepSeek-R1:1.5B         & 0.607 & 0.649 & 0.626 & 0.860 & 0.937 & - \\
        DeepSeek-R1:8B           & 0.648 & 0.684 & 0.665 & 0.935 & 0.966 & -\\
        DeepSeek-R1              & 0.657 & 0.671 & 0.663 & 0.950 & 0.961 & - \\
        DeepSeek-V3              & 0.656 & 0.682 & 0.668 & 0.958 & 0.967 & - \\
        GPT-4o                   & 0.657 & \textbf{0.688} & \textbf{0.671} & \textbf{0.960} & 0.972 & 0.905 \\
    GPT-4o-mini              & \textbf{0.664} & 0.677 & 0.669 & 0.956 & 0.962 & - \\
        o3-mini                  & 0.654 & 0.682 & 0.666 & 0.945 & 0.960 & \textbf{0.930} \\
        Gemini-2.0-Flash         & 0.644 & 0.676 & 0.659 & 0.942 & \textbf{0.976} & 0.898 \\
        Gemini-2.0-Flash-Thinking& 0.637 & 0.678 & 0.656 & 0.951 & 0.963 & 0.903 \\
        Llama 3.1:8B             & 0.650 & 0.668 & 0.658 & 0.953 & 0.964 & - \\
        \bottomrule
    \end{tabular}
    \caption{Automatic (BERTScore and DeepEval) and human evaluation scores across LLMs. Automatic scores are averaged over all 655 responses per model. BERTScore reports recall (Rec.), precision (Prec.), and F1 against ground truth answers. DeepEval reports relevance (Relv.) and faithfulness (Faith.). Human scores are reported only for four models, evaluated on the 20 questions from scenarios 36-40. They average all five responses per question (the 1~MM condition contributes two). Best score per column in \textbf{bold}.}
   \label{tab:scores}
\end{table*}
 
Table~\ref{tab:scores} shows aggregated scores. Automated metrics are tightly clustered: BERTScore F1 ranges from 0.626 (DeepSeek-R1:1.5B) to 0.671 (GPT-4o). This narrow range suggests that BERTScore and DeepEval, which primarily measure surface similarity and contextual alignment with a single reference, struggle to discriminate between models in open-ended decision-making. 
Human evaluation thus might differentiate the models better, although the human scores of the four evaluated models are also close (0.898 to 0.930). The reasoning-focused o3-mini achieves the highest average human score of 0.930, ahead of GPT-4o (0.905), Gemini-2.0-Flash-Thinking (0.903), and Gemini-2.0-Flash (0.898). The ranking between human and automatic scores does not match: GPT-4o leads on BERTScore F1 and DeepEval relevance, but o3-mini leads on human scores. For DeepEval, this might be partially caused by the choice of the judge model: GPT-4o-mini is itself one of the evaluated systems and comes from the same model family as GPT-4o. However, this is also a signal that surface-based automatic metrics may underplay reasoning differences.
 
\begin{table}[htbp]
    \centering
    \small
    \begin{tabular}{lcc}
        \toprule
        \textbf{Condition} & \textbf{BERTScore F1} & \textbf{Human} \\
        \midrule
        CoT             & 0.644 & 0.900 \\
        0 Mental Models & \textbf{0.646} & 0.925 \\
        1 Mental Model  & 0.636 & 0.938 \\
        2 Mental Models & 0.635 & \textbf{0.950} \\
        \bottomrule
    \end{tabular}
    \caption{o3-mini evaluation scores under different prompting conditions: no mental model (0~MM), one mental model (1~MM), two mental models (2~MM), and a Chain-of-Thought baseline (CoT). All scores are computed on the 20 questions from scenarios 36--40. Human scores increase with the number of MMs and are highest for 2~MM, while BERTScore F1 shows the opposite, slight trend.}
    \label{tab:o3mini}
\end{table}
 
\begin{table}
    \centering
    \small
    \setlength{\tabcolsep}{3pt}
    \begin{tabular}{lcccc}
        \toprule
        \textbf{Model} & \textbf{0 MM} & \textbf{1 MM} & \textbf{2 MM} & \textbf{CoT} \\
        \midrule
        GPT-4o                    & 0.875 & 0.912 & \textbf{0.925} & 0.900 \\
        o3-mini                   & 0.925 & 0.938 & \textbf{0.950} & 0.900 \\
        Gemini-2.0-Flash          & 0.875 & 0.900 & \textbf{0.925} & 0.888 \\
        Gemini-2.0-Flash-Thinking & 0.900 & 0.888 & \textbf{0.950} & 0.888 \\
        \midrule
        Average                   & 0.894 & 0.910 & \textbf{0.938} & 0.894 \\
        \bottomrule
    \end{tabular}
    \caption{Human evaluation scores by prompting condition for the four human-evaluated models, on the 20 questions from scenarios 36-40. The 2 MM condition is the top-scoring condition for every model. Best result per row is in \textbf{bold}.}
    \label{tab:cross_model}
\end{table}

\begin{table}
    \centering
    \small
    \setlength{\tabcolsep}{3pt}
    \begin{tabular}{lccc}
        \toprule
        \textbf{Model} & \twohead{No}{MM} & \twohead{Correct}{MM} & \textbf{Spontaneous} \\
        \midrule
        DeepSeek-R1:1.5B                & 84.0\%    & 14.8\%   & 1.2\% \\
        DeepSeek-R1:8B                  & 91.1\%    & 7.5\%    & 1.4\% \\
        DeepSeek-R1                     & 84.1\%    & 9.5\%    & 6.4\% \\
        DeepSeek-V3                     & 83.1\%    & 11.3\%   & 5.6\% \\
        GPT-4o                          & 93.6\%    & 2.7\%    & 3.7\% \\
        GPT-4o-mini                     & 84.6\%    & 8.7\%    & 6.7\% \\
        o3-mini                         & 95.1\%    & 0.0\%    & 4.9\% \\
        Gemini-2.0-Flash                & 93.0\%    & 0.8\%    & 6.3\% \\
        Gemini-2.0-Flash-Thinking       & 97.9\%    & 0.3\%    & 1.8\% \\
        Llama 3.1:8B              & 86.4\%    & 8.1\%    & 5.5\% \\
        \bottomrule
    \end{tabular}
    \caption{Proportion of answers per model that contain no mental model label 
(No MM: answer contains none of the 31 MM names), explicitly name the requested 
model (Correct MM: at least one requested framework named), or spontaneously 
name an unrequested model (Spontaneous: a framework named without 
being prompted). Percentages are calculated over all answers in the 
40-scenario $\times$ 5-prompt dataset (655 answers per model).}
    \label{tab:mm_mentions}
\end{table}
 
\subsection{Using Multiple Points of View}
 
We try to answer the key question whether the LLMs can use multiple points of view. Table~\ref{tab:o3mini} shows o3-mini's performance by number of MMs supplied in the prompt. Human scores are averaged over the 20 human-evaluated questions from scenarios 36-40. Human scores increase from \textbf{0 MMs} (i.e. no MM was explicitly suggested to the LLM) with a human score of 0.925 to \textbf{1 MM} (i.e. one out of two possible models was suggested to the LLM) with a score of 0.938 to \textbf{2 MMs} (i.e. both possible models were suggested to the LLM in a single prompt) with a score of 0.950.
These results suggest (1) that prompting with additional MMs yields qualitatively better responses, and that (2) the model can improve the reasoning if it employs both available models. This suggests that the LLMs can use multiple points of view at the same time and improve the reasoning quality in this way. The \textbf{CoT} prompt reaches a score of 0.900, which is even below the 
0 MM baseline. 
The absolute gain from 0 to 2 MMs is modest, and given the small evaluation set, we cannot claim statistical significance. We instead read these results as a directionally consistent signal.
 
The benefit of mental-model prompting is not isolated to o3-mini (see Table~\ref{tab:cross_model}).
Averaging over the four models evaluated by humans, 1~MM improves 
the human score by 0.016 and 2~MMs by 0.044 over the 0 MM 
baseline. The 2 MM condition is the highest-scoring condition for 
every model: GPT-4o ($0.875 \rightarrow 0.925$), o3-mini ($0.925 
\rightarrow 0.950$), Gemini-2.0-Flash ($0.875 \rightarrow 0.925$), 
and Gemini-2.0-Flash-Thinking ($0.900 \rightarrow 0.950$). In 
contrast, the CoT prompt fails to beat the 2 MM condition for any 
of the four models, and for two of the four models it does not even beat 
the 0 MM baseline.

\subsection{Mental Models Mentions}
 
Another question is whether LLMs actually apply MMs when prompted, or just reproduce their names. We classify each answer into one of three categories using a case-insensitive string match against the 31 MM names that appear in our prompt templates:
\begin{itemize}
    \item \textbf{No MM}: the answer contains none of the 31 MM framework names.
    \item \textbf{Correct MM}: the answer explicitly names at least one of the model(s) requested in its prompt.
    \item \textbf{Spontaneous}: the answer names an MM that was not explicitly requested (we only count the 31 MM names from our collection; other MM frameworks possibly mentioned are not counted).
\end{itemize}
 
We need to note that we mainly use widely utilized MMs in the collection which we expect to be known by LLMs. 
Table~\ref{tab:mm_mentions} shows the results. Even in baseline answers (no MM prompt), several models provide an unprompted MM. For example, DeepSeek-R1 spontaneously advised a graduate car buyer to ``conduct a thorough cost-benefit analysis'' without being asked to use any framework. These spontaneous mentions account for 1-7\% of all output depending on the model, confirming that MM concepts are accessible to LLMs. 
 
Across all models, the No MM column exceeds 80\%. Yet many of these answers still earn high BERTScore and DeepEval scores. Label absence thus must not be confused with reasoning absence. 
The clearest case is o3-mini - it produced 0\% correct-label hits, but 4.9\% spontaneous mentions and, more importantly, earning the highest human evaluation score. Similarly, well performing Gemini-2.0-Flash and Gemini-2.0-Flash-Thinking explicitly name the requested framework in fewer than 1\% of responses. On the other hand, DeepSeek-R1:1.5B with the lowest-quality outputs has the highest rate of Correct MM mentions 
(14.8\%), but it only means it reproduces the requested MM name on the output, sometimes without its deeper understanding.
 
\subsection{Do LLMs Genuinely Combine Mental Models?}
 
The improvement from one to two MMs is encouraging, but an important question 
remains: do LLMs genuinely \textit{integrate} multiple frameworks, or do they 
simply address each in sequence? Given that o3-mini never names the requested MM (0\% correct-label mentions), 
distinguishing true synthesis from sequential treatment is difficult with 
label-based detection alone. Qualitative inspection of responses prompted with 
two MMs suggests that models often blend the underlying reasoning - for 
instance, combining probability estimates from Bayesian Updating with outcome 
weighting from Expected Value - without explicitly acknowledging either 
framework. However, this blending is not universal, and responses occasionally 
treat the two MMs independently.

\section{Conclusion}
 
We studied whether LLMs can apply and combine structured decision-making mental 
models to improve their reasoning. We constructed a novel dataset of 40 
decision-making scenarios and evaluated ten LLMs under zero, one, and two MM 
prompting conditions. Our results show that top-performing LLMs rarely name the framework they apply, yet receive the highest human scores, suggesting that label absence must not be 
confused with reasoning absence. Crucially, in our human evaluation of four LLMs, prompting with two MMs is the top-scoring condition for every studied LLM, and outperforms a CoT 
baseline. Although the evaluation set is small and the differences are not tested for significance, this suggests that LLMs can 
combine mental models, and that doing so can improve their decisions. Confirming whether 
this reflects true synthesis of multiple frameworks rather than sequential 
treatment remains an open challenge, and we consider the development of 
process-oriented evaluation methods for MM combination an important direction 
for future work.

\bibliographystyle{ACM-Reference-Format}
\bibliography{sample-base}

\end{document}